\documentclass[10pt,twocolumn,letterpaper]{article}

\usepackage[pagenumbers]{wacv}

\usepackage[T1]{fontenc}
\usepackage{amsmath}
\usepackage{amssymb}
\usepackage{array}
\usepackage{booktabs}
\usepackage{makecell}
\usepackage{multirow}
\usepackage{placeins}

\definecolor{wacvblue}{rgb}{0.21,0.49,0.74}
\usepackage[breaklinks,colorlinks,allcolors=wacvblue]{hyperref}

\def\confName{WACV}
\def\confYear{2027}

\title{\textit{e}TransUNet: Enhancing Encoder--Decoder Segmentation with Progressive Transformers and Adaptive Attention Mechanism}

\author{Azka Rehman$^{1}$ \quad Muhammad Umar Farooq$^{2}$ \quad Abd Ur Rehman$^{3}$\\
Muhammad Usman$^{4,5}$ \quad Junaid Qadir$^{6}$ \quad Dong-Kyu Chae$^{2}$\\[4pt]
{\small $^{1}$Department of Biomedical Sciences, Seoul National University, Seoul, South Korea}\\
{\small $^{2}$Department of Computer Science, Hanyang University, Seoul, South Korea}\\
{\small $^{3}$Division of Hematology and Oncology, Mayo Clinic, USA}\\
{\small $^{4}$Department of Anesthesiology, Perioperative and Pain Medicine, Stanford University School of Medicine, Stanford, CA, USA}\\
{\small $^{5}$Department of Pathology, Stanford University School of Medicine, Stanford, CA, USA}\\
{\small $^{6}$Qatar University, Doha, Qatar}}

\begin{document}
\maketitle

\begin{abstract}
Medical image segmentation remains challenging when target structures exhibit large variability in shape, size, and texture. Pure convolutional architectures struggle to model long-range spatial dependencies, while Transformer-based methods incur substantial computational overhead and often discard fine local detail. Existing hybrid designs such as TransUNet confine self-attention to a single bottleneck stage, limiting global context integration throughout the network. We propose \textit{e}TransUNet, a hybrid CNN--Transformer encoder--decoder architecture that progressively integrates Transformer layers at deeper encoder stages where spatial resolution is reduced, while preserving efficient convolutional processing at early high-resolution stages. In the encoder, we introduce the enhanced inverted residual (\textit{e}-iRes) block, which employs multi-kernel depthwise convolution with a novel Content-Adaptive Kernel Selection (CAKS) mechanism that dynamically weights different receptive-field branches based on input content. In the decoder, we propose the Content-Adaptive Residual Attention (CARA) block, combining efficient linear attention with channel--spatial recalibration on learned \textit{e}-iRes features, complemented by Residual Attention Gates for selective skip-connection gating. Experiments on six public datasets show that \textit{e}TransUNet consistently outperforms the selected baselines under a unified evaluation setting.
\end{abstract}

\section{Introduction}
\label{sec:intro}
\begin{figure*}[t]
\centering
\includegraphics[width=\textwidth]{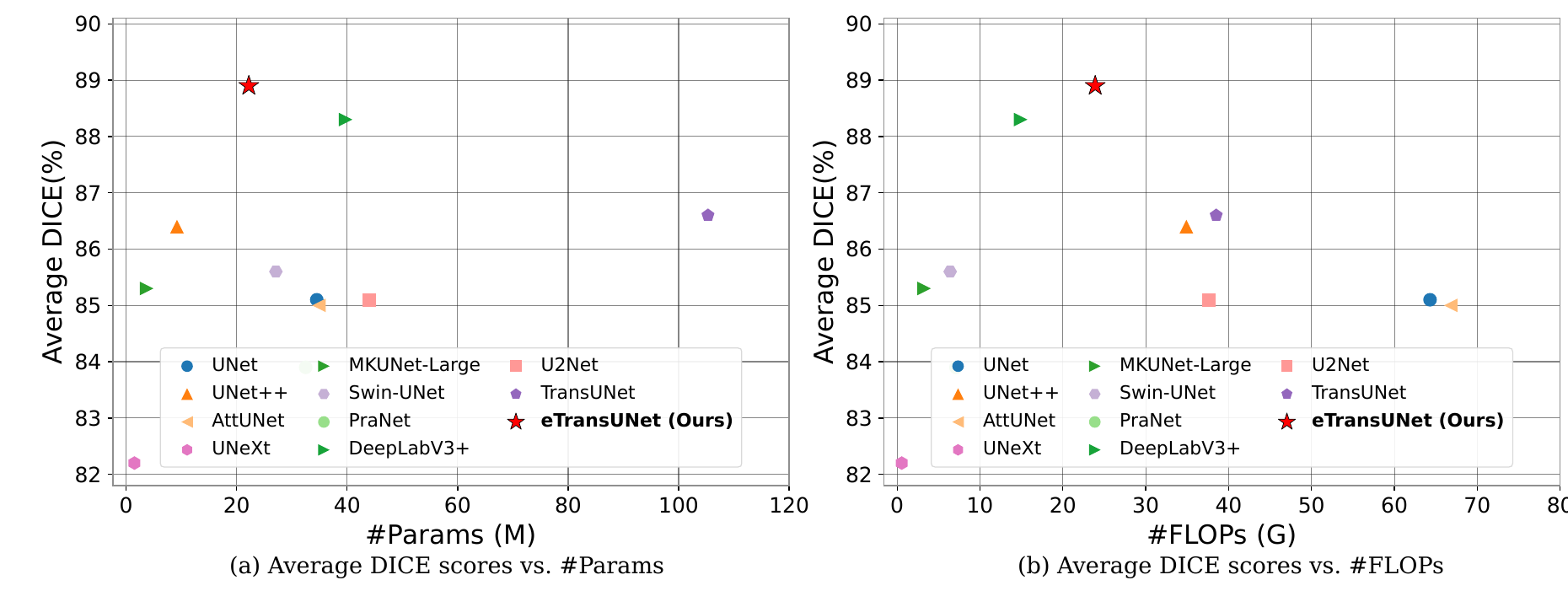}
\caption{Comparison of \textit{e}TransUNet against different SOTA methods on CVC-ClinicDB. As shown, our \textit{e}TransUNet attains the highest DICE score with $22.2$M parameters and $23.9$G FLOPs. Although UNeXt and MKUNet-Large have lower \#Params and \#FLOPs, they yield lower DICE scores. Compared with TransUNet, \textit{e}TransUNet uses $4.7\times$ fewer parameters while improving DICE by $2.3$\%.}
\label{fig:clinicdb_cost_accuracy}
\end{figure*}
Medical image segmentation is fundamental to clinical diagnosis and treatment planning, underpinning tasks such as brain tumor delineation~\cite{ullah2022cascade}, volumetric lung nodule analysis~\cite{usman2020volumetric}, ischemic stroke lesion quantification~\cite{usman2025stroke}, and quantitative computational pathology~\cite{usman2025her2}. Beyond pixel-level delineation, deep learning has also enabled image-level diagnosis, including COVID-19 detection~\cite{latif2020leveraging,ullah2023mtss}, cardiomegaly detection on chest radiographs~\cite{lee2021evaluation}, brain MRI classification~\cite{ullah2020hybrid}, knee osteoarthritis grading~\cite{farooq2023dc}, and opportunistic cardiovascular risk stratification from abdominal CT~\cite{rehman2025opportunistic}. Convolutional neural network (CNN) based encoder--decoder architectures, particularly U-Net~\cite{ronneberger2015unet} and its variants~\cite{zhou2018unetpp,zhou2019unet++,oktay2018attention,ni2019raunet,ullah2023ssmd}, have driven remarkable progress in this field by leveraging skip connections and hierarchical feature extraction to produce dense pixel-wise predictions. Further advances including PraNet~\cite{fan2020pranet} and DeepLabv3+~\cite{chen2018encoder} have refined these designs with parallel attention and multi-scale context aggregation, respectively. However, due to the intrinsic locality of convolution operations, CNN-based methods inherently struggle to model long-range spatial dependencies~\cite{wang2018non}, often yielding suboptimal results when segmenting structures with large variability in shape, size, and texture.

To overcome this limitation, Vision Transformers (ViTs)~\cite{dosovitskiy2020image} have been introduced into medical image segmentation. Pure Transformer architectures such as Swin-Unet~\cite{cao2022swinunet}, which adopts shifted window attention within a U-shaped design, and MedT~\cite{valanarasu2021medt}, which employs lightweight gated axial attention, eliminate convolutions entirely but tend to discard local spatial relationships essential for precise boundary delineation and incur significant computational overhead at high resolutions~\cite{liu2021swin}. To retain convolutional inductive bias, hybrid designs have gained traction across modalities, from mask-transformer networks for teeth segmentation in panoramic radiographs~\cite{kanwal2023mask} to semi-supervised multitask Transformers for thyroid nodule segmentation in ultrasound~\cite{farooq2026ssmt}. Large pretrained foundation models have likewise been compared for opportunistic risk prediction from chest radiographs~\cite{rehman2026chest} and retinal images~\cite{lee2025optimizing}, and large language models are now being evaluated in clinical prescribing tasks~\cite{phongpreecha2026large}. The latest TransUNet~\cite{chen2024transunet} systematically explores Transformer integration in the encoder, decoder, and both, and introduces a Transformer-based decoder that employs mask classification with coarse-to-fine cross-attention to improve small-target segmentation. However, its encoder-side Transformer remains confined to the bottleneck and is not explored at earlier encoder stages. Although TransUNet demonstrates the potential of Transformer-based decoding, its mask-classification formulation introduces additional architectural complexity, and progressive Transformer integration across the encoder hierarchy remains unexplored.

In this work, we propose \textit{e}TransUNet, a hybrid CNN--Transformer architecture that addresses the aforementioned limitations through three key design principles: progressive Transformer integration across the encoder hierarchy, content-adaptive multi-scale convolution, and attention-driven decoder refinement. These three principles define the architectural design. Our four contributions, which also include systematic analysis and empirical validation, are as follows:

\begin{enumerate}
    \item We introduce \textit{e}TransUNet, a hybrid encoder--decoder architecture that \emph{progressively} integrates Transformer layers into CNN encoder stages. Through systematic ablation, we provide an empirical study of Transformer depth and placement within the encoder hierarchy. The results suggest that a graduated strategy consisting of pure CNN processing at early stages, lightweight single-layer Transformers at intermediate stages, and a deeper Transformer at the bottleneck provides a favorable trade-off between segmentation accuracy and computational cost.

    \item We propose an enhanced inverted residual (\textit{e}-iRes) block equipped with Content-Adaptive Kernel Selection (CAKS), which dynamically weights multi-kernel depthwise convolution branches conditioned on input content to enable adaptive receptive-field adjustment across encoder stages.

    \item We design a Content-Adaptive Residual Attention (CARA) block for decoder refinement, combining efficient linear attention with channel--spatial recalibration on top of \textit{e}-iRes features to provide comprehensive feature refinement at multiple decoding levels.

    \item We conduct experiments on six public datasets showing that \textit{e}TransUNet achieves competitive segmentation performance while maintaining computational efficiency.
\end{enumerate}

\section{Literature Review}
\label{sec:related_work}

\subsection{CNN-Based Encoder--Decoder Networks}
U-Net~\cite{ronneberger2015unet} established the dominant encoder--decoder paradigm for medical image segmentation by combining hierarchical convolutional features with skip connections that restore spatial detail. Subsequent models primarily improved individual components of this architecture. UNet++~\cite{zhou2018unetpp,zhou2019unet++} redesigned the skip pathways through nested dense connections to reduce the encoder--decoder semantic gap, while Attention U-Net~\cite{oktay2018attention} and RAUNet~\cite{ni2019raunet} used attention gates to suppress irrelevant encoder responses. Attention-augmented CNNs have also been tailored to specific clinical targets, including selective deeply supervised multi-scale attention for brain tumors~\cite{rehman2023selective}, dual-stage deeply supervised attention for the mandibular canal in cone-beam CT~\cite{usman2022dual}, and gradually deeply supervised self-ensemble attention for thyroid nodules~\cite{farooq2025gdssa}, while adaptive-ROI hard attention restricts processing to the target region for lung nodule segmentation~\cite{usman2023deha,usman2025multi}, and multi-encoder self-distilled networks have been applied to lung nodule detection~\cite{usman2024meds}. DeepLabv3+~\cite{chen2018encoder} enlarged the effective receptive field through atrous spatial pyramid pooling, and PraNet~\cite{fan2020pranet} introduced parallel partial decoding and reverse attention for polyp boundaries. Efficiency-oriented alternatives include UNeXt~\cite{valanarasu2022unext}, which combines early convolutional stages with tokenized MLP blocks, and MK-UNet~\cite{rahman2025mkunet}, which couples multi-kernel depthwise convolution with channel, spatial, and grouped gated attention; LDMRes-Net~\cite{iqbal2024ldmres} similarly targets efficient segmentation on IoT and edge devices, and efficiency has likewise motivated hybrid CNN designs for medical image classification~\cite{alwajih2026phog}, a requirement that grows with the use of mobile health platforms for chronic disease management~\cite{latif2018mobile}. Computational efficiency is equally central in embedded control, where computationally efficient and optimal direct torque control~\cite{rehman2022computationally,rehman2021optimal} and fuzzy model predictive control of inverters~\cite{nguyen2021improved} have been developed. Complementary semi-supervised training strategies, such as the residual-attention, uncertainty-guided mean teacher for breast-mass segmentation in ultrasound~\cite{farooq2023residual}, reduce annotation cost on related benchmarks, and encoder--decoder representations have also been exploited beyond segmentation, for example in multitask adversarial and variational autoencoders for brain age estimation~\cite{usman2026,rehman2026,kanwal2026deeply}. In contrast to manually designed fixed pipelines, nnU-Net~\cite{isensee2021nnunet} automatically configures preprocessing, U-Net topology, training, inference, and post-processing based on dataset-specific characteristics, making it a particularly strong data-adaptive convolutional benchmark. These approaches improve locality, multi-scale representation, skip fusion, computational efficiency, label efficiency, or pipeline configuration, but they do not explicitly study where self-attention should enter the encoder hierarchy.

\subsection{Transformer and Hybrid Segmentation Networks}
Vision Transformers~\cite{dosovitskiy2020image} motivated segmentation models that replace or complement convolution with self-attention. MedT~\cite{valanarasu2021medt} employs gated axial attention to reduce the cost of global interaction, whereas Swin-Unet~\cite{cao2022swinunet} constructs both encoder and decoder from hierarchical shifted-window Transformer blocks, a design that has also been adapted to complex-valued MRI reconstruction~\cite{usman2025complex}, complementing generative adversarial approaches to MRI motion correction~\cite{usman2020retrospective,latif2018automating}. Such pure Transformer designs model long-range dependencies across multiple resolutions, but weaken the convolutional inductive bias useful for learning local boundaries from limited medical data. Transformer representations have also been adapted to specific clinical settings: anatomy-guided representation learning with a Transformer-based network~\cite{farooq2025anatomy} and deblurring masked image modeling for TransUNet~\cite{farooq2025mim} improve thyroid nodule segmentation in ultrasound, and LEG-DINO~\cite{khan2026legdino} governs the fusion of self-supervised DINO features with local evidence for reliable dense prediction. Among general-purpose hybrids, TransUNet~\cite{chen2024transunet} retains a CNN backbone and studies encoder-only, decoder-only, and encoder--decoder Transformer configurations. Its Transformer encoder tokenizes the deepest CNN feature map, while its Transformer decoder refines mask queries through coarse-to-fine cross-attention. nnWNet~\cite{zhou2025nnwnet} instead cascades two encoder--decoder structures into a W-shaped network: convolutional Local Scope Blocks preserve local features, while Transformer-based Global Scope Bridges maintain long-range features and exchange them at each resolution. Its integration with the nnU-Net pipeline also promotes standardized evaluation. TransUNet and nnWNet therefore provide important hybrid alternatives, but neither performs a systematic stage-by-stage study in which Transformer layers are gradually introduced from the bottleneck into selected intermediate CNN encoder stages.

\subsection{Attention-Based Feature Refinement}
Several established mechanisms address information loss during decoding. CBAM~\cite{woo2018cbam} sequentially recalibrates features along channel and spatial dimensions, ResGANet~\cite{cheng2022resgaNet} models group-wise channel and spatial dependencies with residual attention, and linear attention~\cite{katharopoulos2020lin} reduces global aggregation from quadratic to linear complexity. Dense attention has likewise improved COVID-19 detection in chest radiographs~\cite{ullah2023densely}, and multi-scale self-guided attention combined with dynamic self-distillation has been proposed for IoMT-integrated sonography~\cite{usman2024intelligent}. Other researchers have applied deep representation learning to non-imaging signals such as heart sounds~\cite{latif2018phonocardiographic}, speech emotion~\cite{latif2018cross}, and facial expressions~\cite{usman2017facial}, while analogous robustness objectives are pursued in power electronics through iterative learning control~\cite{basit2021robust}, disturbance observers~\cite{ryu2021comparative,ryu2026robust}, nonlinearity mitigation in AC/DC converters~\cite{rehman2024improved}, and state-plane duty control of resonant DC/DC converters~\cite{rehman2023state}, as reviewed for fuel cell electric vehicles in~\cite{rehman2024critical}. EMCAD~\cite{rahman2024emcad} provides a strong decoder-oriented comparison by combining multi-scale depthwise convolution with channel, spatial, and grouped large-kernel gated attention; with a hierarchical PVTv2 encoder, it couples long-range encoding with an efficient cascaded convolutional decoder. Recent decoder-centered work~\cite{wazir2025rethinking} further demonstrates the effectiveness of depth-to-space upsampling, residual linear attention, and channel--spatial refinement for transferring multi-scale encoder features. The architectural contribution of the decoder lies in the coordinated integration of complementary local multi-kernel processing, efficient global aggregation, and channel--spatial recalibration at every decoding stage, while Res-AG filters each encoder skip before fusion. This coordinated decoder is paired with the progressively augmented encoder rather than evaluated as an isolated attention module.

\begin{table*}[t]
\centering
\scriptsize
\setlength{\tabcolsep}{4.0pt}
\renewcommand{\arraystretch}{1.13}
\caption{Comparison of key architectural features among representative medical image segmentation frameworks and the proposed \textit{e}TransUNet.}
\label{tab:architecture_features}
\begin{tabular}{lcccccc}
\toprule
\textbf{Framework} & \makecell{\textbf{Explicit local}\\\textbf{convolution}} & \makecell{\textbf{Long-range}\\\textbf{self-attention}} & \makecell{\textbf{Progressive}\\\textbf{placement study}} & \makecell{\textbf{Adaptive multi-}\\\textbf{kernel fusion}} & \makecell{\textbf{Attention-gated}\\\textbf{CNN skips}} & \makecell{\textbf{Attention-based}\\\textbf{decoder}} \\
\midrule
U-Net~\cite{ronneberger2015unet}             & $\checkmark$ & $\times$     & $\times$     & $\times$     & $\times$     & $\times$ \\
UNet++~\cite{zhou2018unetpp}                 & $\checkmark$ & $\times$     & $\times$     & $\times$     & $\times$     & $\times$ \\
nnU-Net~\cite{isensee2021nnunet}             & $\checkmark$ & $\times$     & $\times$     & $\times$     & $\times$     & $\times$ \\
Attention U-Net~\cite{oktay2018attention}     & $\checkmark$ & $\times$     & $\times$     & $\times$     & $\checkmark$ & $\times$ \\
DeepLabV3+~\cite{chen2018encoder}             & $\checkmark$ & $\times$     & $\times$     & $\times$     & $\times$     & $\times$ \\
PraNet~\cite{fan2020pranet}                   & $\checkmark$ & $\times$     & $\times$     & $\times$     & $\times$     & $\checkmark$ \\
UNeXt~\cite{valanarasu2022unext}              & $\checkmark$ & $\times$     & $\times$     & $\times$     & $\times$     & $\times$ \\
MK-UNet~\cite{rahman2025mkunet}               & $\checkmark$ & $\times$     & $\times$     & $\times$     & $\checkmark$ & $\checkmark$ \\
EMCAD (PVTv2-B2)~\cite{rahman2024emcad}       & $\checkmark$ & $\checkmark$ & $\times$     & $\times$     & $\checkmark$ & $\checkmark$ \\
Swin-UNet~\cite{cao2022swinunet}              & $\times$     & $\checkmark$ & $\times$     & $\times$     & $\times$     & $\checkmark$ \\
TransUNet~\cite{chen2024transunet}             & $\checkmark$ & $\checkmark$ & $\times$     & $\times$     & $\times$     & $\checkmark$ \\
\textbf{\textit{e}TransUNet (ours)}           & $\checkmark$ & $\checkmark$ & $\checkmark$ & $\checkmark$ & $\checkmark$ & $\checkmark$ \\
\bottomrule
\end{tabular}
\end{table*}

\subsection{Research Gap and Positioning}
Table~\ref{tab:architecture_features} exposes a persistent architectural gap. CNN models, including the self-configuring nnU-Net~\cite{isensee2021nnunet}, preserve local structure but lack explicit long-range interaction; pure Transformer networks provide broader context but replace high-resolution convolutional processing; and existing hybrids generally introduce self-attention at fixed locations or compare only coarse encoder-versus-decoder placement. nnWNet~\cite{zhou2025nnwnet} enables continuous local/global feature flow at every scale, while EMCAD~\cite{rahman2024emcad} concentrates complementary convolutional attention mechanisms in the decoder, but neither isolates gradual encoder-stage placement as the controlled design variable. To the best of our knowledge, this is the first controlled investigation that treats the \emph{gradual incorporation} of Transformer layers across a CNN encoder hierarchy as the primary design variable, jointly examining their depth and stage placement to identify an effective combination. The resulting framework keeps stages~1--2 convolutional, places lightweight Transformers at stages~3--4, and reserves deeper global reasoning for the bottleneck. Its novelty lies in this end-to-end organization and in coupling the selected encoder arrangement with an attention-refined decoder, rather than in claiming novelty for every reused mechanism. Evaluation on six public datasets and comparison with CNN, Transformer, MLP, self-configuring, and hybrid baselines test whether this framework-level design generalizes across different modalities and target structures.

\begin{figure*}[t]
\centering
\includegraphics[width=\textwidth]{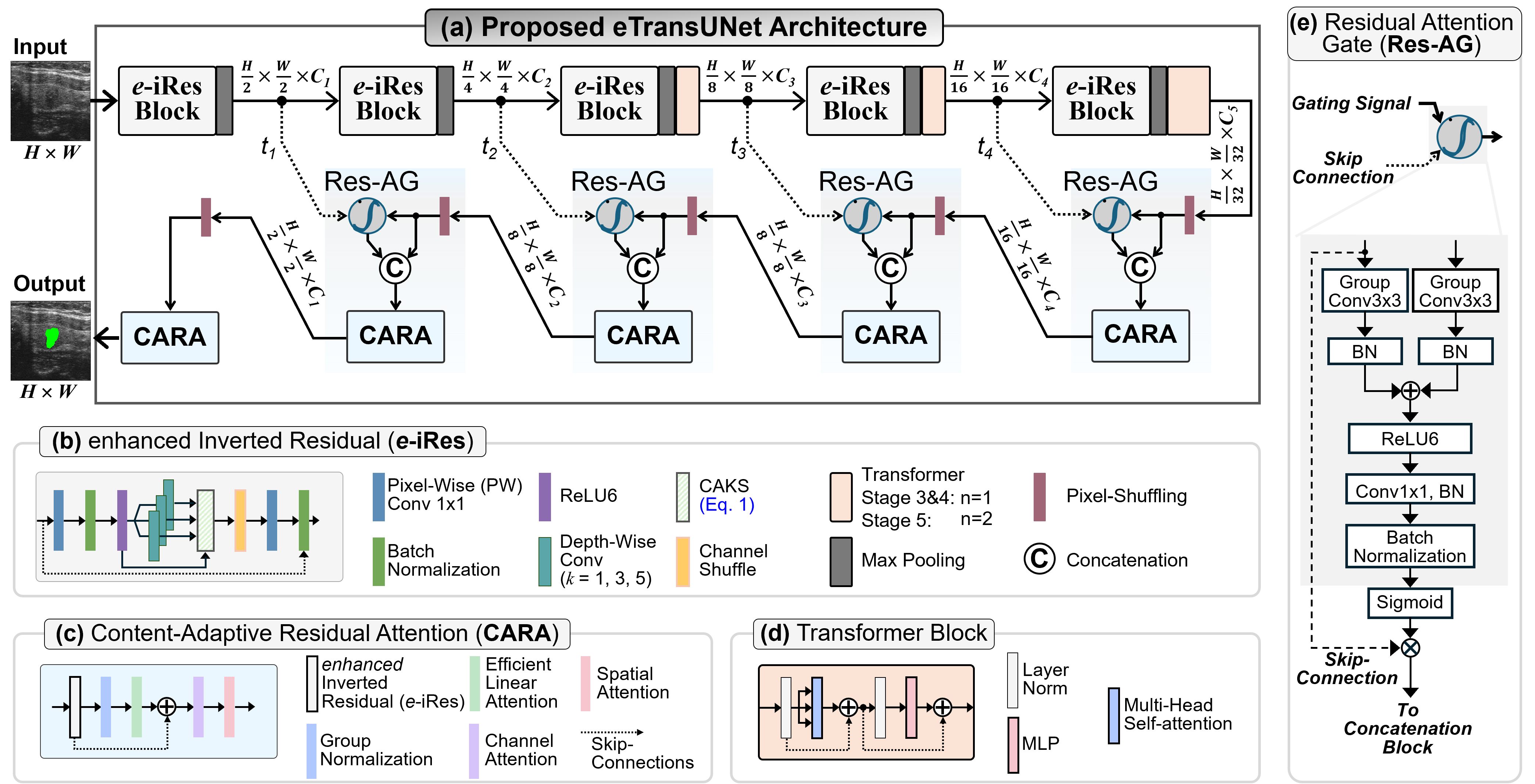}
\caption{Overall architecture and principal modules of the proposed \textit{e}TransUNet. (a)~For an input of spatial size $H\!\times\!W$, five \textit{e}-iRes encoder stages produce features at resolutions $H/2$ through $H/32$ with channels $(C_1,\ldots,C_5)=(64,128,256,256,384)$. Stages~3 and~4 append one 4-head Transformer layer, whereas the stage-5 bottleneck uses two 8-head layers. Four encoder features $\{\mathbf{t}_1,\ldots,\mathbf{t}_4\}$ are filtered by Res-AG, concatenated with the corresponding upsampled decoder features, and processed by CARA; a fifth CARA stage restores full resolution without an encoder skip before the $1\!\times\!1$ prediction head. (b)~The \textit{e}-iRes block expands channels, applies parallel $1\!\times\!1$, $3\!\times\!3$, and $5\!\times\!5$ depthwise convolutions, fuses them using per-input CAKS weights, performs channel shuffle and pointwise projection, and adds a residual connection. (c)~CARA combines \textit{e}-iRes fusion with group-normalized efficient linear attention in a residual path, followed by channel and spatial attention. (d)~Each Pre-LN Transformer layer contains residual multi-head self-attention and MLP sublayers with factorized 2D positional embeddings. (e)~Res-AG fuses the upsampled decoder gating signal with an encoder skip, computes shared group-wise channel and spatial gates, and residually reweights the skip before concatenation.}
\label{fig:network}
\end{figure*}

\section{Method}
\label{sec:method}

\subsection{Overview}
\label{sec:overview}
The overall architecture of the proposed \textit{e}TransUNet is illustrated in Fig.~\ref{fig:network}(a). The network follows a five-stage encoder--decoder design. Early encoder stages focus on efficient local feature extraction, while deeper stages progressively incorporate Transformer layers~\cite{dosovitskiy2020image} to model long-range spatial dependencies. Each encoder stage employs a novel enhanced inverted residual (\textit{e}-iRes) block with content-adaptive multi-kernel depthwise convolution for dynamic receptive-field adjustment. In the decoder, encoder features are selectively fused through Residual Attention Gates (Res-AG)~\cite{cheng2022resgaNet} and refined by our proposed Content-Adaptive Residual Attention (CARA) block, which employs efficient linear attention~\cite{katharopoulos2020lin} and channel--spatial recalibration~\cite{woo2018cbam} on learned \textit{e}-iRes features.

Throughout this paper, \textit{e}TransUNet refers exclusively to the 22.2M-parameter configuration with encoder channels $(C_1,C_2,C_3,C_4,C_5)=(64,128,256,256,384)$ and two Transformer layers at the bottleneck. This exact instantiation contains 22,211,253 trainable parameters and has a measured computational cost of approximately 23.9G for a $1\times3\times256\times256$ input. Other channel widths or constructor defaults are not variants of the proposed framework evaluated in this paper.

\subsection{Encoder Architecture}
\label{sec:encoder}
The encoder comprises five hierarchical stages with increasing channel capacity $(C_1, C_2, C_3, C_4, C_5) = (64, 128, 256, 256, 384)$ and decreasing spatial resolution. Each stage~$s$ applies an \textit{e}-iRes block that maps $C_{s-1}$ input channels to $C_s$ output channels (with $C_0\!=\!3$ for the RGB input), followed by $2\!\times\!2$ max pooling. Stages~3--5 are further augmented with Transformer blocks to capture global context at reduced resolutions.

\subsubsection{\textit{e}-iRes Block.}
The \textit{e}-iRes block follows an inverted residual~\cite{sandler2018mobilenetv2} design (Fig.~\ref{fig:network}(b)). Given input $\mathbf{X}\!\in\!\mathbb{R}^{H \times W \times C_{\text{in}}}$, channels are first expanded from $C_{\text{in}}$ to $2C_{\text{in}}$ via $1\!\times\!1$ pointwise convolution~\cite{howard2017mobilenets}, batch normalization (BN)~\cite{ioffe2015batch}, and ReLU6 activation~\cite{sandler2018mobilenetv2}, yielding $\mathbf{Z}_{\text{exp}} = \mathcal{P}_{\text{exp}}(\mathbf{X})$. The expanded features are processed by three parallel depthwise convolutions~\cite{howard2017mobilenets} with kernel sizes $k\!\in\!\{1,3,5\}$, producing scale-specific feature maps $\{\mathbf{O}_k\}_{k=1,3,5} = \{\mathcal{D}_k(\mathbf{Z}_{\text{exp}})\}_{k=1,3,5}$, where $\mathcal{D}_k$ denotes depthwise convolution with kernel $k\!\times\!k$. Unlike prior multi-kernel designs~\cite{rahman2025mkunet} that aggregate depthwise outputs via fixed summation, we propose Content-Adaptive Kernel Selection (CAKS), which dynamically weights each kernel branch based on input content. Whereas selective kernel networks~\cite{li2019selective,wang2021sk} apply per-channel attention, CAKS operates at the \emph{kernel level} with a single scalar weight per branch. CAKS extracts a global context vector via global average pooling on $\mathbf{Z}_{\text{exp}}$ and predicts importance weights through a bottleneck MLP:
\begin{equation}
\label{eq:caks_weights}
\mathbf{w} = \operatorname{Softmax}\!\left(\mathbf{W}_2 \!\cdot\! \operatorname{ReLU}\!\left(\mathbf{W}_1 \!\cdot\! \operatorname{GAP}(\mathbf{Z}_{\text{exp}})\right)\right) \in \mathbb{R}^{N_k}.
\end{equation}
Here $N_k\!=\!3$, $\mathbf{W}_1\!\in\!\mathbb{R}^{r \times 2C_{\text{in}}}$, $\mathbf{W}_2\!\in\!\mathbb{R}^{N_k \times r}$, and $r\!=\!\max(2C_{\text{in}}/16,\,8)$. The adaptively weighted output is $\operatorname{CAKS}(\mathbf{Z}_{\text{exp}},\,\{\mathbf{O}_k\}) = \sum_{i=1}^{N_k} w_i \cdot \mathbf{O}_{k_i}$, enabling the network to emphasise larger receptive fields for smooth regions and smaller ones for fine detail~\cite{chen2020dynamic}. The CAKS output undergoes channel shuffle~\cite{zhang2018shufflenet} for inter-group information exchange, then a $1\!\times\!1$ pointwise projection with BN~\cite{ioffe2015batch} restores $C_{\text{out}}$ channels. The complete \textit{e}-iRes block is:
\begin{equation}
\label{eq:eires}
\mathbf{Y} = \mathbf{X} + \mathcal{P}_{\text{proj}}\!\left(\mathcal{S}\!\left(\operatorname{CAKS}\!\left(\mathbf{Z}_{\text{exp}},\,\left\{\mathcal{D}_k(\mathbf{Z}_{\text{exp}})\right\}\right)\right)\right).
\end{equation}

\subsubsection{Progressive Transformer Integration.}
Pure convolutional encoders inherently lack global context modelling. Inspired by the latest TransUNet design~\cite{chen2024transunet}, we progressively integrate self-attention at deeper stages where spatial resolution is reduced and the computational cost of attention is manageable. Stages~1--2 ($C_1\!=\!64$, $C_2\!=\!128$) rely solely on \textit{e}-iRes blocks to extract low-level features (edges, textures) and produce skip connections $\mathbf{t}_1,\mathbf{t}_2$. Stages~3--4 ($C_3\!=\!256$, $C_4\!=\!256$) append a single-layer Transformer with 4~attention heads after each \textit{e}-iRes block to capture mid-range dependencies, yielding skip connections $\mathbf{t}_3,\mathbf{t}_4$. Stage~5 (bottleneck, $C_5\!=\!384$) employs 2~stacked Transformer layers with 8~heads for comprehensive global reasoning. All Transformer blocks use Pre--Layer Normalization (Pre-LN) architecture with factorised 2D positional embeddings ($\mathbf{E}_H\!+\!\mathbf{E}_W$):
\begin{align}
\label{eq:transformer_layer}
\mathbf{Z}' &= \mathbf{Z}_{\text{pos}} + \operatorname{MHSA}\!\left(\operatorname{LN}(\mathbf{Z}_{\text{pos}})\right), \nonumber \\
\mathbf{Z}_{\text{out}} &= \mathbf{Z}' + \operatorname{MLP}\!\left(\operatorname{LN}(\mathbf{Z}')\right).
\end{align}
Here MHSA denotes multi-head self-attention, LN is layer normalization, and MLP is a two-layer feed-forward network. This progressive strategy ensures that computationally expensive self-attention is applied only at reduced resolutions, while convolutional inductive bias is preserved in early high-resolution stages.

\subsection{Decoder Architecture}
\label{sec:decoder}
The decoder consists of five progressive upsampling stages. Each stage first applies Pixel Shuffle~\cite{shi2016real} upsampling to double the spatial resolution, then refines features through our proposed CARA block (Content-Adaptive Residual Attention). For stages~1--4, the upsampled features also serve as the gating signal for Res-AG and are concatenated with the gated encoder skip connections before entering CARA. Stage~5 operates at full input resolution where no encoder skip connections exist after spatial downsampling; hence CARA receives only the learned upsampled features. To selectively suppress irrelevant encoder activations, we employ Res-AG~\cite{cheng2022resgaNet} on skip connections (Fig.~\ref{fig:network}(e)). The gating signal $\mathbf{g}_l$ is the Pixel Shuffle~\cite{shi2016real} upsampled output from the preceding decoder stage, providing decoded context at the target resolution. Res-AG concatenates $\mathbf{g}_l$ and encoder skip features $\mathbf{t}_l$, computes group-wise channel and spatial attention over $G$~channel groups, and applies them multiplicatively with a residual connection to preserve original skip information:
\begin{equation}
\label{eq:resag}
\begin{aligned}
\mathbf{q}_l &= \operatorname{ReLU}\!\left(\operatorname{BN}\!\left(
  \operatorname{Conv}_{1\times1}([\mathbf{g}_l;\,\mathbf{t}_l])\right)\right), \\
\widetilde{\mathbf{t}}_l &= \mathbf{t}_l + \operatorname{BN}\!\left(
  \operatorname{GroupAttn}(\mathbf{q}_l) \odot \mathbf{t}_l\right).
\end{aligned}
\end{equation}
Compared to standard additive attention gates~\cite{rahman2025mkunet}, Res-AG provides finer recalibration through dual channel--spatial gating within each group, better suited for the heterogeneous structures in medical images.

\subsubsection{CARA Block.}
The CARA block (Fig.~\ref{fig:network}(c)) is the core decoder refinement unit, applied identically across all five decoding stages. Given input features $\mathbf{F}_l$, the block first applies an \textit{e}-iRes block for content-adaptive multi-scale fusion, yielding $\mathbf{Z}_l = \textit{e}\text{-iRes}(\mathbf{F}_l)$. The output is then refined through three sequential attention mechanisms. Efficient linear attention (ELA)~\cite{katharopoulos2020lin} aggregates global context with $\mathcal{O}(N)$ complexity using the feature map $\phi(x)\!=\!\operatorname{elu}(x)\!+\!1$, and is applied residually after group normalization (GN)~\cite{wu2018group}, such that $\mathbf{R}_l = \mathbf{Z}_l + \operatorname{ELA}\!\left(\operatorname{GN}(\mathbf{Z}_l)\right)$. Sequential channel attention (CA) and spatial attention (SA)~\cite{woo2018cbam} then recalibrate features along complementary dimensions, where $\mathbf{C}_l = \operatorname{CA}(\mathbf{R}_l) \odot \mathbf{R}_l$ and $\mathbf{D}_l = \operatorname{SA}(\mathbf{C}_l) \odot \mathbf{C}_l$. This three-stage design ensures that ELA provides efficient global context aggregation complementing the local multi-scale fusion of the \textit{e}-iRes block, while CA and SA enable fine-grained channel and spatial recalibration for precise boundary delineation. The segmentation output is produced via a $1\!\times\!1$ convolution on the final stage output, i.e., $\widehat{\mathbf{y}} = \operatorname{Conv}_{1\times1}(\mathbf{D}_5) \in \mathbb{R}^{H \times W \times K}$.

\begin{table*}[t]
\centering
\caption{Comparison of \textit{e}TransUNet with existing segmentation networks in parameters, FLOPs, and Dice (\%, mean$\pm$std) on six datasets; best results in \textbf{bold}.}
\scriptsize
\setlength{\tabcolsep}{3pt}
\renewcommand{\arraystretch}{1.05}
\resizebox{\textwidth}{!}{%
\begin{tabular}{lcccccccc}
\toprule
\textbf{Model} & \textbf{Params} & \textbf{FLOPs} & \textbf{BUSI} & \textbf{CVC-ClinicDB} & \textbf{CVC-ColonDB} & \textbf{DSB} & \textbf{TNBC} & \textbf{DDTI} \\
 & (M) & (G) & & & & & & \\
\midrule
UNet~\cite{ronneberger2015unet} & 34.5 & 64.3 & 72.7$\pm$28.6 & 85.1$\pm$16.5 & 80.3$\pm$30.1 & 87.7$\pm$5.1 & 73.3$\pm$6.3 & 69.3$\pm$23.7 \\
UNet++~\cite{zhou2018unetpp} & 9.2 & 34.9 & 76.4$\pm$21.6 & 86.4$\pm$17.3 & 82.4$\pm$25.2 & 88.6$\pm$5.3 & 74.8$\pm$6.5 & 80.4$\pm$18.5 \\
AttUNet~\cite{oktay2018attention} & 34.9 & 66.8 & 75.7$\pm$27.9 & 85.0$\pm$21.2 & 75.0$\pm$30.9 & 90.9$\pm$8.7 & 73.8$\pm$2.8 & 76.9$\pm$18.2 \\
UNeXt~\cite{valanarasu2022unext} & 1.5 & 0.56 & 74.1$\pm$23.9 & 82.2$\pm$18.3 & 84.7$\pm$16.7 & 89.7$\pm$6.4 & 65.0$\pm$8.2 & 67.7$\pm$19.2 \\
MKUNet-Large~\cite{rahman2025mkunet} & 3.7 & 3.25 & 75.4$\pm$26.8 & 85.3$\pm$14.3 & 79.0$\pm$23.3 & 88.1$\pm$9.5 & 72.8$\pm$5.9 & 74.4$\pm$18.5 \\
Swin-UNet~\cite{cao2022swinunet} & 27.1 & 6.4 & 75.5$\pm$30.3 & 85.6$\pm$13.0 & 83.3$\pm$21.4 & 90.8$\pm$5.2 & 73.4$\pm$8.4 & 75.6$\pm$19.9 \\
PraNet~\cite{fan2020pranet} & 32.5 & 7.1 & 78.9$\pm$24.9 & 83.9$\pm$25.3 & 81.2$\pm$24.5 & 85.9$\pm$7.5 & 68.3$\pm$6.8 & 79.4$\pm$16.4 \\
DeepLabV3+~\cite{chen2018encoder} & 39.7 & 14.9 & 78.8$\pm$21.5 & 88.3$\pm$14.1 & 85.6$\pm$19.9 & 89.7$\pm$5.9 & 74.9$\pm$7.2 & 76.8$\pm$17.7 \\
U2Net~\cite{Qin_2020_PR} & 44.0 & 37.6 & 79.8$\pm$33.0 & 85.1$\pm$18.0 & 84.4$\pm$20.0 & 90.6$\pm$9.0 & 73.8$\pm$6.0 & 76.2$\pm$19.0 \\
TransUNet~\cite{chen2024transunet} & 105.3 & 38.5 & 80.6$\pm$19.8 & 86.6$\pm$19.6 & 85.3$\pm$21.0 & 91.4$\pm$1.2 & 73.2$\pm$7.2 & 77.1$\pm$20.5 \\
\midrule
\textbf{\textit{e}TransUNet (Ours)} & 22.2 & 23.9 & \textbf{81.7$\pm$17.0} & \textbf{88.9$\pm$16.7} & \textbf{87.0$\pm$15.3} & \textbf{91.7$\pm$4.8} & \textbf{76.2$\pm$6.8} & \textbf{80.8$\pm$14.7} \\
\bottomrule
\end{tabular}}
\label{tab:sota_comparison}
\end{table*}

\section{Datasets and Experimental Details}

\subsection{Datasets}
We evaluate \textit{e}TransUNet on six public datasets covering four binary medical image segmentation tasks: breast lesions, polyps, nuclei, and thyroid nodules. The BUSI dataset~\cite{al2020dataset} contains 780 breast ultrasound images; after excluding 133 normal images without lesion masks, 647 lesion-containing images are used. For polyp segmentation, CVC-ClinicDB~\cite{bernal2015wm} and CVC-ColonDB~\cite{vazquez2017benchmark} contain 612 and 380 colonoscopy frames, respectively. For nuclei segmentation, DSB2018~\cite{caicedo2019nucleus} contains 670 microscopy images, while TNBC~\cite{naylor2018segmentation} contains 50 H\&E-stained breast-cancer regions of interest. For thyroid-nodule segmentation, DDTI~\cite{pedraza2015open} contains 637 grayscale ultrasound images. The instance-level masks in DSB2018 are merged into a single binary foreground mask for each image, and the grayscale DDTI images are replicated across three channels before being passed to the network.

For each dataset, one of ten predefined folds is held out for testing, while approximately 10\% of the remaining samples are used for validation. This produces approximate training, validation, and testing proportions of 81\%, 9\%, and 10\%, respectively. Results are reported for a single fixed fold, rather than averaged across all ten folds. Identical split indices are used for all compared methods.

\subsection{Training and Evaluation Protocol}

The models are implemented in PyTorch 1.11.0 with CUDA 11.3 and trained on a single NVIDIA A40 GPU. Images and masks are resized to $256\times256$ pixels. Images are converted to RGB and normalized with ImageNet mean $(0.485,0.456,0.406)$ and standard deviation $(0.229,0.224,0.225)$; masks are binarized after resizing. During training, we apply random horizontal and vertical flips, $90^{\circ}$ rotations, shift--scale--rotation, and brightness/contrast perturbation. Validation and test images undergo only resizing and normalization.

The 22.2M-parameter \textit{e}TransUNet configuration and all comparison models are optimized for 200 epochs with a batch size of 16 using AdamW with an initial learning rate of $10^{-4}$ and weight decay of $10^{-5}$. A cosine-annealing schedule decreases the learning rate to $10^{-6}$ over the complete 200-epoch schedule. The objective is $\mathcal{L}=0.5\mathcal{L}_{\mathrm{BCE}}+0.5\mathcal{L}_{\mathrm{Dice}}$. No patience-based early stopping is used; instead, the checkpoint attaining the highest validation Dice score is retained for evaluation. At test time, sigmoid probabilities are thresholded at 0.5. Dice and IoU are computed independently for every test image and reported as mean$\pm$standard deviation. Model complexity is measured using the same 22.2M configuration for a $1\times3\times256\times256$ input. \textit{Source code will be released upon acceptance.}

\section{Results}
\label{sec:results}

\subsection{Comparison with State-of-the-Art}
\label{sec:sota}
Table~\ref{tab:sota_comparison} compares \textit{e}TransUNet with ten representative CNN-based, Transformer-based, and hybrid segmentation models across six benchmarks. Conventional CNN architectures, including UNet~\cite{ronneberger2015unet}, UNet++~\cite{zhou2018unetpp}, Attention UNet~\cite{oktay2018attention}, UNeXt~\cite{valanarasu2022unext}, and MKUNet~\cite{rahman2025mkunet}, generally exhibit lower computational cost but inferior performance. More advanced CNN models such as PraNet~\cite{fan2020pranet}, DeepLabV3+~\cite{chen2018encoder}, and U2Net~\cite{Qin_2020_PR}, as well as Transformer-based architectures including Swin-UNet~\cite{cao2022swinunet} and TransUNet~\cite{chen2024transunet}, achieve improved accuracy at the expense of higher parameter counts or computational complexity. Despite maintaining a moderate model size (22.2M parameters), \textit{e}TransUNet achieves the highest Dice scores across all six datasets, demonstrating that progressive Transformer integration in the encoder and attention-driven decoder refinement provide an effective balance between accuracy and efficiency.

The two views in Fig.~\ref{fig:clinicdb_cost_accuracy} make this trade-off explicit on CVC-ClinicDB. In the parameter comparison, \textit{e}TransUNet attains the highest DICE ($88.9\%$) with $22.2$M parameters, requiring $4.7\times$ fewer parameters than TransUNet while improving DICE by $2.3$\%. DeepLabV3+ is the nearest competitor in accuracy ($88.3\%$) but uses $1.8\times$ more parameters. In the FLOP comparison, \textit{e}TransUNet requires $23.9$G FLOPs, a $38\%$ reduction from TransUNet's $38.5$G, although it is higher than DeepLabV3+ and the lightweight UNeXt and MKUNet-Large models. These lower-cost models occupy the lower-left region of the plots but yield lower DICE.

\subsection{Ablation Study}
We evaluate the contribution of each component on the BUSI dataset using identical training settings. Starting from a TransUNet-like baseline (Config.~A), we progressively integrate the proposed modules. As shown in Table~\ref{tab:ablation}, adding lightweight Transformers at encoder stages~3--4 (B) improves Dice from 76.2\% to 78.4\%, indicating the benefit of distributing self-attention beyond the bottleneck. Incorporating \textit{e}-iRes blocks (C) further increases Dice to 79.3\%, while replacing the decoder with CARA (D) yields 80.5\%. Finally, adding Res-AG gating (E, full model) achieves 81.7\% Dice and reduces variance ($\pm22.5$ to $\pm17.0$). Overall, each component consistently improves performance, validating the full design.

\begin{table}[t]
\centering
\scriptsize
\setlength{\tabcolsep}{3pt}
\renewcommand{\arraystretch}{1.05}
\caption{Incremental ablation on BUSI.}
\begin{tabular}{c c c c c c c}
\toprule
Cfg & T3\&4 & \textit{e}-iRes & CARA & ResAG & Dice & IoU \\
\midrule
A & $\times$ & $\times$ & $\times$ & $\times$ & 76.2$\pm$22.5 & 68.1 \\
B & $\checkmark$ & $\times$ & $\times$ & $\times$ & 78.4$\pm$19.0 & 70.0 \\
C & $\checkmark$ & $\checkmark$ & $\times$ & $\times$ & 79.3$\pm$20.2 & 71.6 \\
D & $\checkmark$ & $\checkmark$ & $\checkmark$ & $\times$ & 80.5$\pm$19.1 & 72.8 \\
E & $\checkmark$ & $\checkmark$ & $\checkmark$ & $\checkmark$ & \textbf{81.7$\pm$17.0} & 73.1 \\
\bottomrule
\end{tabular}
\label{tab:ablation}
\end{table}

\begin{figure*}[t]
\centering
\includegraphics[width=0.9\textwidth]{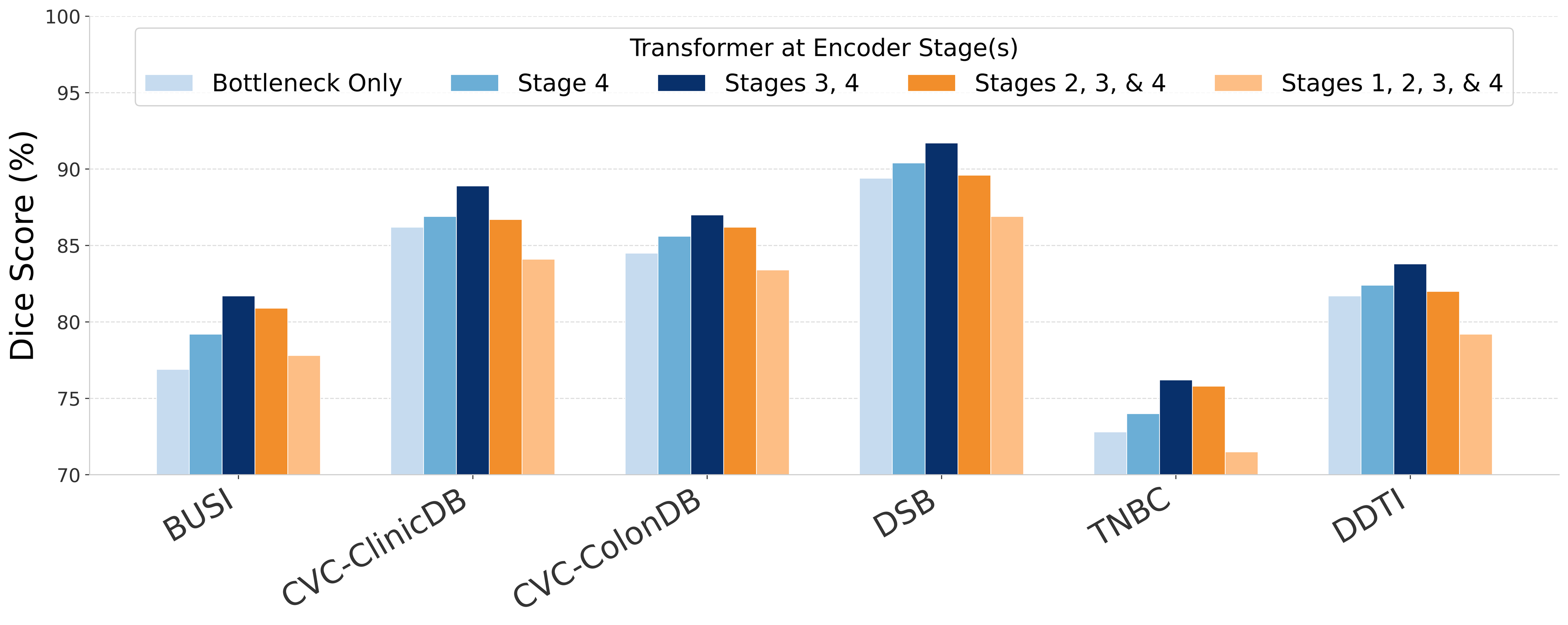}
\caption{Effect of incrementally adding lightweight Transformer blocks to encoder stages across six datasets.}
\label{fig:transformer_stage_ablation}
\end{figure*}

\begin{figure*}[t]
\centering
\includegraphics[width=0.68\textwidth]{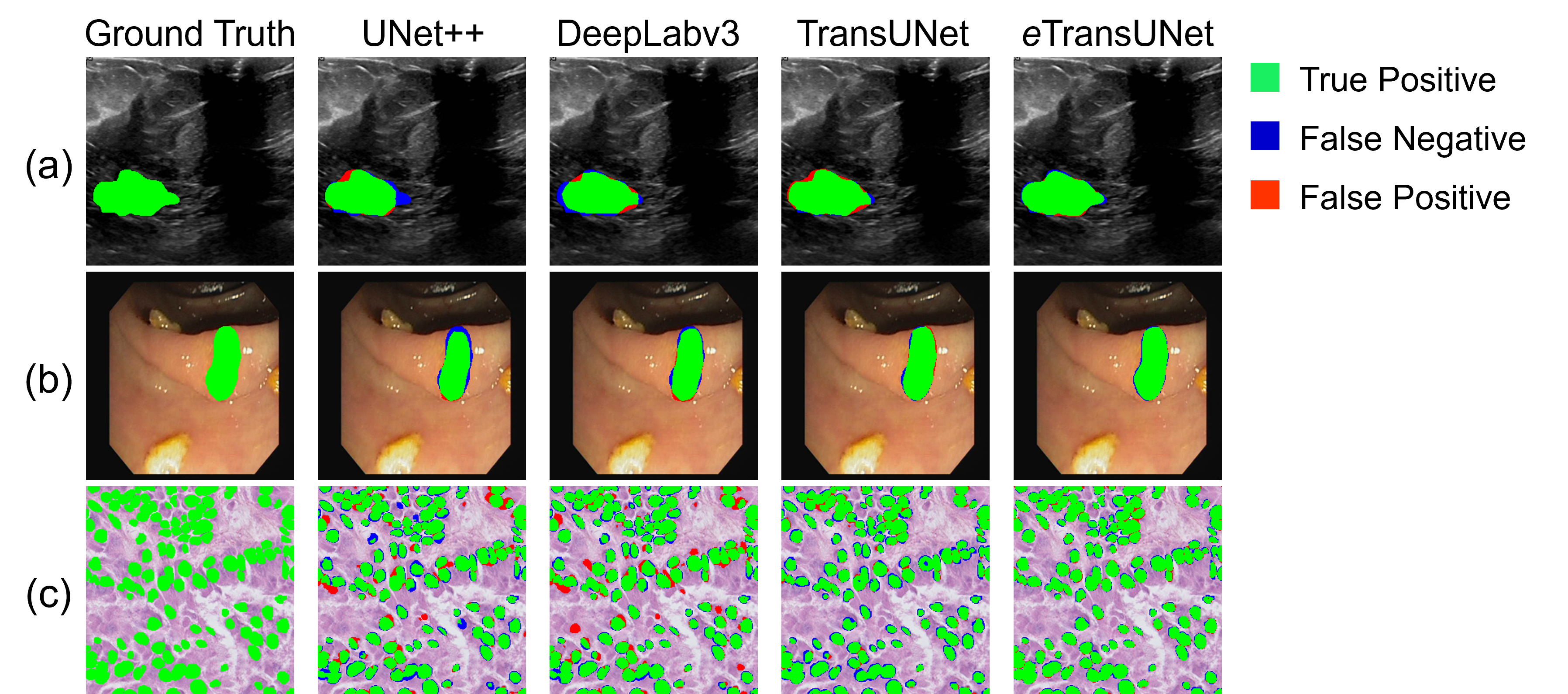}
\caption{Result visualization on (a)~BUSI, (b)~CVC-ClinicDB, and (c)~TNBC. Columns from left to right: ground truth, UNet++, DeepLabV3+, TransUNet, and \textit{e}TransUNet (ours). Green, blue, and red denote true-positive, false-negative, and false-positive pixels, respectively.}
\label{fig:qualitative}
\end{figure*}

Furthermore, we progressively extend self-attention from the bottleneck (stage~5) toward shallower stages. Introducing Transformers at stage~4 improves performance, while applying them at both stages~3 and~4 achieves the best results across datasets. Extending attention to stage~2 or stage~1 consistently degrades performance. This is attributed to resolution: stages~3--4 ($H/8$, $H/16$) provide semantically rich yet computationally tractable representations, whereas early high-resolution stages introduce excessive token interactions that disrupt local feature learning. These results indicate that restricting lightweight Transformers to deeper encoder stages offers the optimal accuracy--efficiency trade-off.

\subsection{Qualitative Analysis}
\label{sec:qualitative}
For qualitative analysis, we compare the three top-performing models from the quantitative evaluation. Fig.~\ref{fig:qualitative} shows representative results on BUSI, CVC-ClinicDB, and TNBC. UNet++ and DeepLabV3+ exhibit larger boundary deviations, with noticeable over-segmentation relative to the ground-truth masks. TransUNet reduces these errors, but still produces visible false-positive and false-negative regions around object boundaries. In contrast, the proposed \textit{e}TransUNet achieves closer agreement with the ground truth by better preserving target shape and reducing both under-segmentation and over-segmentation. This improved boundary delineation is particularly important in medical imaging, where accurate lesion or nuclei quantification directly affects downstream assessment, such as tumor size estimation and disease burden analysis.

\FloatBarrier
\section{Conclusion}
This study aims to reveal that the synergy between convolution and Transformer modeling can be more effectively exploited for medical image segmentation through improved feature extraction and attention-guided encoder--decoder design. To this end, we proposed \textit{e}TransUNet, a hybrid CNN--Transformer architecture that progressively introduces Transformer layers at deeper encoder stages, where reduced spatial resolution enables efficient global context modeling, while preserving convolutional processing in early high-resolution stages. The encoder is strengthened by the proposed enhanced inverted residual (\textit{e}-iRes) block with Content-Adaptive Kernel Selection (CAKS) for adaptive multi-scale feature extraction. In the decoder, efficient linear attention is combined with channel and spatial recalibration to refine fused representations and improve boundary delineation. Extensive experiments on six public benchmarks demonstrate that \textit{e}TransUNet consistently achieves strong segmentation performance across diverse medical imaging tasks.

{\small
\bibliographystyle{ieeenat_fullname}
\bibliography{main}

@article{latif2020leveraging,
  title        = {Leveraging Data Science to Combat {COVID-19}: A Comprehensive Review},
  author       = {Latif, Siddique and Usman, Muhammad and Manzoor, Sanaullah and Iqbal, Waleed and Qadir, Junaid and Tyson, Gareth and Castro, Ignacio and Razi, Adeel and Boulos, Maged N. Kamel and Weller, Adrian and Crowcroft, Jon},
  journal      = {IEEE Transactions on Artificial Intelligence},
  volume       = {1},
  number       = {1},
  pages        = {85--103},
  month        = aug,
  year         = {2020},
  doi          = {10.1109/tai.2020.3020521}
}

@article{latif2018phonocardiographic,
  title        = {Phonocardiographic Sensing Using Deep Learning for Abnormal Heartbeat Detection},
  author       = {Latif, Siddique and Usman, Muhammad and Rana, Rajib and Qadir, Junaid},
  journal      = {IEEE Sensors Journal},
  volume       = {18},
  number       = {22},
  pages        = {9393--9400},
  month        = nov,
  year         = {2018},
  doi          = {10.1109/jsen.2018.2870759}
}

@inproceedings{latif2018cross,
  title        = {Cross Lingual Speech Emotion Recognition: {Urdu} vs. {Western} Languages},
  author       = {Latif, Siddique and Qayyum, Adnan and Usman, Muhammad and Qadir, Junaid},
  booktitle    = {2018 International Conference on Frontiers of Information Technology (FIT)},
  pages        = {88--93},
  publisher    = {IEEE},
  month        = dec,
  year         = {2018},
  doi          = {10.1109/fit.2018.00023}
}

@article{ullah2022cascade,
  title        = {Cascade Multiscale Residual Attention {CNNs} with Adaptive {ROI} for Automatic Brain Tumor Segmentation},
  author       = {Ullah, Zahid and Usman, Muhammad and Jeon, Moongu and Gwak, Jeonghwan},
  journal      = {Information Sciences},
  volume       = {608},
  pages        = {1541--1556},
  month        = aug,
  year         = {2022},
  doi          = {10.1016/j.ins.2022.07.044}
}

@article{usman2020retrospective,
  title        = {Retrospective Motion Correction in Multishot {MRI} Using Generative Adversarial Network},
  author       = {Usman, Muhammad and Latif, Siddique and Asim, Muhammad and Lee, Byoung-Dai and Qadir, Junaid},
  journal      = {Scientific Reports},
  volume       = {10},
  number       = {1},
  pages        = {4786},
  month        = mar,
  year         = {2020},
  doi          = {10.1038/s41598-020-61705-9}
}

@article{usman2020volumetric,
  title        = {Volumetric Lung Nodule Segmentation Using Adaptive {ROI} with Multi-View Residual Learning},
  author       = {Usman, Muhammad and Lee, Byoung-Dai and Byon, Shi-Sub and Kim, Sung-Hyun and Lee, Byung-il and Shin, Yeong-Gil},
  journal      = {Scientific Reports},
  volume       = {10},
  number       = {1},
  pages        = {12839},
  month        = jul,
  year         = {2020},
  doi          = {10.1038/s41598-020-69817-y}
}

@article{ullah2023densely,
  title        = {Densely Attention Mechanism Based Network for {COVID-19} Detection in Chest {X}-Rays},
  author       = {Ullah, Zahid and Usman, Muhammad and Latif, Siddique and Gwak, Jeonghwan},
  journal      = {Scientific Reports},
  volume       = {13},
  number       = {1},
  pages        = {261},
  month        = jan,
  year         = {2023},
  doi          = {10.1038/s41598-022-27266-9}
}

@article{ullah2023ssmd,
  title        = {{SSMD-UNet}: Semi-Supervised Multi-Task Decoders Network for Diabetic Retinopathy Segmentation},
  author       = {Ullah, Zahid and Usman, Muhammad and Latif, Siddique and Khan, Asifullah and Gwak, Jeonghwan},
  journal      = {Scientific Reports},
  volume       = {13},
  number       = {1},
  pages        = {9087},
  month        = jun,
  year         = {2023},
  doi          = {10.1038/s41598-023-36311-0}
}

@article{iqbal2024ldmres,
  title        = {{LDMRes-Net}: A Lightweight Neural Network for Efficient Medical Image Segmentation on {IoT} and Edge Devices},
  author       = {Iqbal, Shahzaib and Khan, Tariq M. and Naqvi, Syed S. and Naveed, Asim and Usman, Muhammad and Khan, Haroon Ahmed and Razzak, Imran},
  journal      = {IEEE Journal of Biomedical and Health Informatics},
  volume       = {28},
  number       = {7},
  pages        = {3860--3871},
  month        = jul,
  year         = {2024},
  doi          = {10.1109/jbhi.2023.3331278}
}

@article{ullah2023mtss,
  title        = {{MTSS-AAE}: Multi-Task Semi-Supervised Adversarial Autoencoding for {COVID-19} Detection Based on Chest {X}-Ray Images},
  author       = {Ullah, Zahid and Usman, Muhammad and Gwak, Jeonghwan},
  journal      = {Expert Systems with Applications},
  volume       = {216},
  pages        = {119475},
  month        = apr,
  year         = {2023},
  doi          = {10.1016/j.eswa.2022.119475}
}

@article{usman2022dual,
  title        = {Dual-Stage Deeply Supervised Attention-Based Convolutional Neural Networks for Mandibular Canal Segmentation in {CBCT} Scans},
  author       = {Usman, Muhammad and Rehman, Azka and Saleem, Amal Muhammad and Jawaid, Rabeea and Byon, Shi-Sub and Kim, Sung-Hyun and Lee, Byoung-Dai and Heo, Min-Suk and Shin, Yeong-Gil},
  journal      = {Sensors},
  volume       = {22},
  number       = {24},
  pages        = {9877},
  month        = dec,
  year         = {2022},
  doi          = {10.3390/s22249877}
}

@article{lee2021evaluation,
  title        = {Evaluation of the Feasibility of Explainable Computer-Aided Detection of Cardiomegaly on Chest Radiographs Using Deep Learning},
  author       = {Lee, Mu Sook and Kim, Yong Soo and Kim, Minki and Usman, Muhammad and Byon, Shi Sub and Kim, Sung Hyun and Lee, Byoung Il and Lee, Byoung-Dai},
  journal      = {Scientific Reports},
  volume       = {11},
  number       = {1},
  pages        = {16885},
  month        = aug,
  year         = {2021},
  doi          = {10.1038/s41598-021-96433-1}
}

@inproceedings{usman2017facial,
  title        = {Using Deep Autoencoders for Facial Expression Recognition},
  author       = {Usman, Muhammad and Latif, Siddique and Qadir, Junaid},
  booktitle    = {2017 13th International Conference on Emerging Technologies (ICET)},
  pages        = {1--6},
  publisher    = {IEEE},
  month        = dec,
  year         = {2017},
  doi          = {10.1109/icet.2017.8281753}
}

@article{usman2023deha,
  title        = {{DEHA-Net}: A Dual-Encoder-Based Hard Attention Network with an Adaptive {ROI} Mechanism for Lung Nodule Segmentation},
  author       = {Usman, Muhammad and Shin, Yeong-Gil},
  journal      = {Sensors},
  volume       = {23},
  number       = {4},
  pages        = {1989},
  month        = feb,
  year         = {2023},
  doi          = {10.3390/s23041989}
}

@article{latif2018automating,
  title        = {Automating Motion Correction in Multishot {MRI} Using Generative Adversarial Networks},
  author       = {Latif, Siddique and Asim, Muhammad and Usman, Muhammad and Qadir, Junaid and Rana, Rajib},
  journal      = {arXiv preprint arXiv:1811.09750},
  year         = {2018},
  eprint       = {1811.09750},
  archiveprefix= {arXiv},
  doi          = {10.48550/arXiv.1811.09750}
}

@incollection{latif2018mobile,
  title        = {Mobile Technologies for Managing Non-Communicable Diseases in Developing Countries},
  author       = {Latif, Siddique and Khan, Muhammad Yasir and Qayyum, Adnan and Qadir, Junaid and Usman, Muhammad and Ali, Syed Mustafa and Abbasi, Qammer Hussain and Imran, Muhammad Ali},
  booktitle    = {Mobile Applications and Solutions for Social Inclusion},
  pages        = {261--287},
  address      = {Hershey, PA, USA},
  publisher    = {IGI Global},
  year         = {2018},
  doi          = {10.4018/978-1-5225-5270-3.ch011}
}

@article{usman2024meds,
  title        = {{MEDS-Net}: Multi-Encoder Based Self-Distilled Network with Bidirectional Maximum Intensity Projections Fusion for Lung Nodule Detection},
  author       = {Usman, Muhammad and Rehman, Azka and Shahid, Abdullah and Latif, Siddique and Shin, Yeong-Gil},
  journal      = {Engineering Applications of Artificial Intelligence},
  volume       = {129},
  pages        = {107597},
  month        = mar,
  year         = {2024},
  doi          = {10.1016/j.engappai.2023.107597}
}

@article{rehman2023selective,
  title        = {Selective Deeply Supervised Multi-Scale Attention Network for Brain Tumor Segmentation},
  author       = {Rehman, Azka and Usman, Muhammad and Shahid, Abdullah and Latif, Siddique and Qadir, Junaid},
  journal      = {Sensors},
  volume       = {23},
  number       = {4},
  pages        = {2346},
  month        = feb,
  year         = {2023},
  doi          = {10.3390/s23042346}
}

@article{usman2026,
  title        = {Advancing Metaverse-Based Healthcare with Multimodal Neuroimaging Fusion via Multi-Task Adversarial Variational Autoencoder for Brain Age Estimation},
  author       = {Usman, Muhammad and Rehman, Azka and Shahid, Abdullah and Rehman, Abd Ur and Gho, Sung-Min and Lee, Aleum and Khan, Tariq M. and Razzak, Imran},
  journal      = {IEEE Journal of Biomedical and Health Informatics},
  volume       = {30},
  number       = {3},
  pages        = {1867--1875},
  month        = mar,
  year         = {2026},
  doi          = {10.1109/jbhi.2024.3505421}
}

@article{usman2024intelligent,
  title        = {Intelligent Healthcare System for {IoMT}-Integrated Sonography: Leveraging Multi-Scale Self-Guided Attention Networks and Dynamic Self-Distillation},
  author       = {Usman, Muhammad and Rehman, Azka and Masood, Sharjeel and Khan, Tariq Mahmood and Qadir, Junaid},
  journal      = {Internet of Things},
  volume       = {25},
  pages        = {101065},
  month        = apr,
  year         = {2024},
  doi          = {10.1016/j.iot.2024.101065}
}

@article{farooq2025gdssa,
  title        = {{GDSSA-Net}: A Gradually Deeply Supervised Self-Ensemble Attention Network for {IoMT}-Integrated Thyroid Nodule Segmentation},
  author       = {Farooq, Muhammad Umar and Ghafoor, Haris and Rehman, Azka and Usman, Muhammad and Chae, Dong-Kyu},
  journal      = {Internet of Things},
  volume       = {31},
  pages        = {101598},
  month        = may,
  year         = {2025},
  doi          = {10.1016/j.iot.2025.101598}
}

@article{usman2025multi,
  title        = {Multi-Encoder Self-Adaptive Hard Attention Network with Maximum Intensity Projections for Lung Nodule Segmentation},
  author       = {Usman, Muhammad and Rehman, Azka and Rehman, Abd Ur and Shahid, Abdullah and Khan, Tariq Mahmood and Razzak, Imran and Chung, Minyoung and Shin, Yeong-Gil},
  journal      = {Computers in Biology and Medicine},
  volume       = {197},
  pages        = {111059},
  month        = oct,
  year         = {2025},
  doi          = {10.1016/j.compbiomed.2025.111059}
}

@article{rehman2026,
  title        = {{SA-AVAE}: A Sex-Aware Adversarial Variational Autoencoder Network for Biological Brain Age Estimation in {IoMT}-Enabled Multimodal Neuroimages},
  author       = {Rehman, Abd Ur and Rehman, Azka and Farooq, Muhammad Umar and Lee, Taehyun and Khan, Tariq M. and Razzak, Imran and Gho, Sung-Min and Lee, Aleum and Chae, Dong-Kyu and Usman, Muhammad},
  journal      = {Internet of Things},
  volume       = {37},
  pages        = {101893},
  month        = may,
  year         = {2026},
  doi          = {10.1016/j.iot.2026.101893}
}

@article{alwajih2026phog,
  title        = {{PHOG-Net}: An Interpretable and Efficient Hybrid {CNN} Framework for Medical Image Classification Using Gradient Histogram Integration},
  author       = {Al-Wajih, Ebrahim and Usman, Muhammad and Qadir, Junaid},
  journal      = {Applied Soft Computing},
  volume       = {196},
  pages        = {115104},
  month        = jun,
  year         = {2026},
  doi          = {10.1016/j.asoc.2026.115104}
}

@inproceedings{farooq2026ssmt,
  title        = {{SSMT-Net}: A Semi-Supervised Multitask Transformer-Based Network for Thyroid Nodule Segmentation in Ultrasound Images},
  author       = {Farooq, Muhammad Umar and Rehman, Abd Ur and Rehman, Azka and Usman, Muhammad and Chae, Dong-Kyu},
  booktitle    = {2026 IEEE/CVF Winter Conference on Applications of Computer Vision (WACV)},
  pages        = {6069--6079},
  publisher    = {IEEE},
  month        = mar,
  year         = {2026},
  doi          = {10.1109/wacv61042.2026.00587}
}

@article{usman2025her2,
  title        = {Reducing Barriers to {AI} Deployment in Pathology: An Image Source-Agnostic {AI} Pipeline for Quantifying {HER2} Amplification},
  author       = {Usman, Muhammad and Tokuyama, Minami and Bean, Gregory and Dussaq, Alex and Montine, Thomas and Phongpreecha, Thanaphong and Aghaeepour, Nima and Yang, Eric},
  journal      = {Laboratory Investigation},
  volume       = {105},
  number       = {3},
  pages        = {103817},
  month        = mar,
  year         = {2025},
  doi          = {10.1016/j.labinv.2024.103817}
}

@inproceedings{usman2025complex,
  title        = {Complex {Swin} Transformer for Accelerating Enhanced {SMWI} Reconstruction},
  author       = {Usman, Muhammad and Gho, Sung-Min},
  booktitle    = {Proceedings of the International Society for Magnetic Resonance in Medicine ({ISMRM}) Annual Meeting \& Exhibition},
  pages        = {2651},
  address      = {Honolulu, HI, USA},
  month        = may,
  year         = {2025},
  note         = {Abstract 2651; arXiv:2512.22202}
}

@article{phongpreecha2026large,
  title        = {Large Language Model Performance in Neonatal Parenteral Nutrition Examinations and Prescribing},
  author       = {Phongpreecha, Thanaphong and Vikram, Chandra and Khor, Rayden and Parsons, Andrew and Reiss, Jonathan and Sankar, Meera N. and Ly, Matthew and Ng, Taryn and Mozer, Marisa and Orcutt, Alissa and Pedro, Temitope and Sierras, Sydney and Usman, Muhammad and Yang, Eric and Butler, Jeffrey and Warren, Jontae and Beam, Kristyn S. and Stevenson, David K. and Chock, Valerie and Kerner, John A. and Gaskari, Shabnam and Aghaeepour, Nima},
  journal      = {JAMA Network Open},
  volume       = {9},
  number       = {12},
  pages        = {e2648251},
  month        = dec,
  year         = {2026},
  doi          = {10.1001/jamanetworkopen.2026.48251}
}

@misc{khan2026legdino,
  title        = {{LEG-DINO}: Local-Evidence-Governed {DINO} Fusion for Reliable Dense Prediction in Medical Image Segmentation},
  author       = {Khan, Tariq Mahmood and Porntaveetus, Thantrira and Alinejad-Rokny, Hamid and Iqbal, Shahzaib and Usman, Muhammad and Razzak, Imran},
  howpublished = {SSRN preprint 7299983},
  year         = {2026},
  doi          = {10.2139/ssrn.7299983}
}

@article{lee2025optimizing,
  title        = {Optimizing Retinal Images Based Carotid Atherosclerosis Prediction with Explainable Foundation Models},
  author       = {Lee, Hyeokjong and Kim, Jaewon and Kwak, Sangmin and Rehman, Azka and Park, Sang Min and Chang, Jooyoung},
  journal      = {npj Digital Medicine},
  volume       = {8},
  number       = {1},
  pages        = {582},
  month        = sep,
  year         = {2025},
  doi          = {10.1038/s41746-025-01957-9}
}

@article{rehman2025opportunistic,
  title        = {Opportunistic {AI} for Enhanced Cardiovascular Disease Risk Stratification Using Abdominal {CT} Scans},
  author       = {Rehman, Azka and Kim, Jaewon and Lee, Hyeokjong and Chang, Jooyoung and Park, Sang Min},
  journal      = {Computerized Medical Imaging and Graphics},
  volume       = {120},
  pages        = {102493},
  month        = mar,
  year         = {2025},
  doi          = {10.1016/j.compmedimag.2025.102493}
}

@article{rehman2026chest,
  title        = {Opportunistic Screening of Carotid Atherosclerosis and Cardiovascular Mortality Risk Using Chest Radiographs: A Comparative Study of Foundation Models},
  author       = {Rehman, Azka and Kim, Jaewon and Lee, Hyeokjong and Chang, Jooyoung and Park, Sang Min},
  journal      = {Journal of the American Heart Association},
  volume       = {15},
  number       = {17},
  pages        = {e048485},
  month        = sep,
  year         = {2026},
  doi          = {10.1161/jaha.125.048485}
}

@article{farooq2025anatomy,
  title        = {Anatomy-Guided Representation Learning Using a Transformer-Based Network for Thyroid Nodule Segmentation in Ultrasound Images},
  author       = {Farooq, Muhammad Umar and Rehman, Abd Ur and Rehman, Azka and Usman, Muhammad and Chae, Dong-Kyu and Qadir, Junaid},
  journal      = {arXiv preprint arXiv:2512.12662},
  year         = {2025},
  eprint       = {2512.12662},
  archiveprefix= {arXiv},
  doi          = {10.48550/arXiv.2512.12662}
}

@article{usman2025stroke,
  title        = {Dual-Encoder Transformer-Based Multimodal Learning for Ischemic Stroke Lesion Segmentation Using Diffusion {MRI}},
  author       = {Usman, Muhammad and Rehman, Azka and Rehman, Muhammad Mutti Ur and Rehman, Abd Ur and Farooq, Muhammad Umar},
  journal      = {arXiv preprint arXiv:2512.20436},
  year         = {2025},
  eprint       = {2512.20436},
  archiveprefix= {arXiv},
  doi          = {10.48550/arXiv.2512.20436}
}

@article{ullah2020hybrid,
  title        = {A Hybrid Image Enhancement Based Brain {MRI} Images Classification Technique},
  author       = {Ullah, Zahid and Farooq, Muhammad Umar and Lee, Su-Hyun and An, Donghyeok},
  journal      = {Medical Hypotheses},
  volume       = {143},
  pages        = {109922},
  month        = oct,
  year         = {2020},
  doi          = {10.1016/j.mehy.2020.109922}
}

@article{farooq2023residual,
  title        = {Residual Attention Based Uncertainty-Guided Mean Teacher Model for Semi-Supervised Breast Masses Segmentation in {2D} Ultrasonography},
  author       = {Farooq, Muhammad Umar and Ullah, Zahid and Gwak, Jeonghwan},
  journal      = {Computerized Medical Imaging and Graphics},
  volume       = {104},
  pages        = {102173},
  month        = mar,
  year         = {2023},
  doi          = {10.1016/j.compmedimag.2022.102173}
}

@article{kanwal2023mask,
  title        = {Mask-Transformer-Based Networks for Teeth Segmentation in Panoramic Radiographs},
  author       = {Kanwal, Mehreen and Rehman, Muhammad Mutti Ur and Farooq, Muhammad Umar and Chae, Dong-Kyu},
  journal      = {Bioengineering},
  volume       = {10},
  number       = {7},
  pages        = {843},
  month        = jul,
  year         = {2023},
  doi          = {10.3390/bioengineering10070843}
}

@article{farooq2023dc,
  title        = {{DC-AAE}: Dual Channel Adversarial Autoencoder with Multitask Learning for {KL}-Grade Classification in Knee Radiographs},
  author       = {Farooq, Muhammad Umar and Ullah, Zahid and Khan, Asifullah and Gwak, Jeonghwan},
  journal      = {Computers in Biology and Medicine},
  volume       = {167},
  pages        = {107570},
  month        = dec,
  year         = {2023},
  doi          = {10.1016/j.compbiomed.2023.107570}
}

@inproceedings{farooq2025mim,
  title        = {{MIM-TransUNet}: A Deblurring Masked Image Modeling Approach for Robust Thyroid Nodule Segmentation},
  author       = {Farooq, Muhammad Umar and Chae, Dong-Kyu},
  booktitle    = {Proceedings of the {IEIE} Summer Conference (Institute of Electronics and Information Engineers)},
  pages        = {4500--4503},
  address      = {Jeju, Korea},
  month        = jun,
  year         = {2025}
}

@article{kanwal2026deeply,
  title        = {Deeply Supervised Multitask Autoencoder for Biological Brain Age Estimation Using Structural Magnetic Resonance Imaging},
  author       = {Kanwal, Mehreen and Son, Yunsik},
  journal      = {Engineering Applications of Artificial Intelligence},
  volume       = {182},
  pages        = {115966},
  month        = oct,
  year         = {2026},
  doi          = {10.1016/j.engappai.2026.115966}
}

@article{rehman2024critical,
  title        = {A Critical Review of Recent Industrial Developments, Trends, and Future Perspectives of Power Electronic Systems: Fuel Cell Electric Vehicles},
  author       = {Rehman, Abd Ur and Ryu, Sang-Wook and Park, Hyunghu and Jung, Jin-Woo},
  journal      = {IEEE Transactions on Industrial Informatics},
  volume       = {20},
  number       = {4},
  pages        = {6060--6074},
  month        = apr,
  year         = {2024},
  doi          = {10.1109/tii.2023.3347736}
}

@article{rehman2021optimal,
  title        = {An Optimal Direct Torque Control Strategy for Surface-Mounted Permanent Magnet Synchronous Motor Drives},
  author       = {Rehman, Abd Ur and Choi, Han Ho and Jung, Jin-Woo},
  journal      = {IEEE Transactions on Industrial Informatics},
  volume       = {17},
  number       = {11},
  pages        = {7390--7400},
  month        = nov,
  year         = {2021},
  doi          = {10.1109/tii.2021.3053107}
}

@article{basit2021robust,
  title        = {A Robust Iterative Learning Control Technique to Efficiently Mitigate Disturbances for Three-Phase Standalone Inverters},
  author       = {Basit, Bilal Abdul and Rehman, Abd Ur and Choi, Han Ho and Jung, Jin-Woo},
  journal      = {IEEE Transactions on Industrial Electronics},
  volume       = {69},
  number       = {4},
  pages        = {3233--3244},
  month        = apr,
  year         = {2022},
  doi          = {10.1109/tie.2021.3071695}
}

@article{rehman2022computationally,
  title        = {Computationally Efficient Deadbeat Direct Torque Control Considering Speed Dynamics for a Surface-Mounted {PMSM} Drive},
  author       = {Rehman, Abd Ur and Basit, Bilal Abdul and Choi, Han Ho and Jung, Jin-Woo},
  journal      = {IEEE/ASME Transactions on Mechatronics},
  volume       = {27},
  number       = {5},
  pages        = {3407--3418},
  month        = oct,
  year         = {2022},
  doi          = {10.1109/tmech.2021.3140077}
}

@article{nguyen2021improved,
  title        = {Improved Continuous Control Set Model Predictive Control for Three-Phase {CVCF} Inverters: Fuzzy Logic Approach},
  author       = {Nguyen, Anh Tuan and Ryu, Sang-Wook and Rehman, Abd Ur and Choi, Han Ho and Jung, Jin-Woo},
  journal      = {IEEE Access},
  volume       = {9},
  pages        = {75158--75168},
  year         = {2021},
  doi          = {10.1109/access.2021.3081718}
}

@article{ryu2021comparative,
  title        = {A Comparative Study on Reduced-Order Disturbance Observer-Based Optimal Control Strategies for Surface-Mounted {PMSM} Drives},
  author       = {Ryu, Sang-Wook and Kim, Jinuk and Rehman, Abd Ur and Choi, Han Ho and Jung, Jin-Woo},
  journal      = {IEEE Access},
  volume       = {9},
  pages        = {122983--122994},
  year         = {2021},
  doi          = {10.1109/access.2021.3110259}
}

@article{rehman2024improved,
  title        = {An Improved Nonlinearities Mitigation Based Control of a Bridgeless Single-Stage {AC/DC} Converter with Enhanced Reliability},
  author       = {Rehman, Abd Ur and Park, Hyunghu and Ahmed, Aneel and Kim, Minsung and Jung, Jin-Woo},
  journal      = {IEEE Transactions on Industrial Electronics},
  volume       = {72},
  number       = {1},
  pages        = {318--329},
  month        = jan,
  year         = {2025},
  doi          = {10.1109/tie.2024.3406849}
}

@article{ryu2026robust,
  title        = {Robust Deadbeat Load Torque Observer-Based Direct Torque and Flux Control for Enhanced Speed and Torque Dynamics in {SPMSM} Drives},
  author       = {Ryu, Sang-Wook and Basit, Bilal Abdul and Rehman, Abd Ur and Park, Hyunghu and Choi, Han Ho and Jung, Jin-Woo},
  journal      = {IEEE Access},
  volume       = {14},
  pages        = {56531--56541},
  year         = {2026},
  doi          = {10.1109/access.2026.3682849}
}

@article{rehman2023state,
  title        = {State-Plane Trajectory-Based Duty Control of a Resonant Bidirectional {DC/DC} Converter with Balanced Capacitors Stress},
  author       = {Rehman, Abd Ur and Kim, Minsung and Jung, Jin-Woo},
  journal      = {Mathematics},
  volume       = {11},
  number       = {14},
  pages        = {3222},
  month        = jul,
  year         = {2023},
  doi          = {10.3390/math11143222}
}

@inproceedings{ronneberger2015unet,
  title={{U-Net}: Convolutional networks for biomedical image segmentation},
  author={Ronneberger, Olaf and Fischer, Philipp and Brox, Thomas},
  booktitle={MICCAI},
  pages={234--241},
  year={2015}
}

@inproceedings{zhou2018unetpp,
  title={{UNet++}: A nested {U-Net} architecture for medical image segmentation},
  author={Zhou, Zongwei and Rahman Siddiquee, Md Mahfuzur and Tajbakhsh, Nima and Liang, Jianming},
  booktitle={DLMIA Workshop, MICCAI},
  pages={3--11},
  year={2018}
}

@article{oktay2018attention,
  title={Attention {U-Net}: Learning where to look for the pancreas},
  author={Oktay, Ozan and Schlemper, Jo and Folgoc, Loic Le and Lee, Matthew and Heinrich, Mattias and Misawa, Kazunari and Mori, Kensaku and McDonagh, Steven and Hammerla, Nils Y and Kainz, Bernhard and Glocker, Ben and Rueckert, Daniel},
  journal={arXiv preprint arXiv:1804.03999},
  year={2018}
}

@inproceedings{fan2020pranet,
  title={{PraNet}: Parallel reverse attention network for polyp segmentation},
  author={Fan, Deng-Ping and Ji, Ge-Peng and Zhou, Tao and Chen, Geng and Fu, Huazhu and Shen, Jianbing and Shao, Ling},
  booktitle={MICCAI},
  pages={263--273},
  year={2020}
}

@inproceedings{chen2018encoder,
  title={Encoder-decoder with atrous separable convolution for semantic image segmentation},
  author={Chen, Liang-Chieh and Zhu, Yukun and Papandreou, George and Schroff, Florian and Adam, Hartmut},
  booktitle={ECCV},
  pages={801--818},
  year={2018}
}

@inproceedings{cao2022swinunet,
  title={Swin-{UNet}: {Unet}-like pure transformer for medical image segmentation},
  author={Cao, Hu and Wang, Yueyue and Chen, Joy and Jiang, Dongsheng and Zhang, Xiaopeng and Tian, Qi and Wang, Manning},
  booktitle={ECCV Workshops},
  pages={205--218},
  year={2022}
}

@article{valanarasu2021medt,
  title={Medical transformer: Gated axial-attention for medical image segmentation},
  author={Valanarasu, Jeya Maria Jose and Oza, Poojan and Hacihaliloglu, Ilker and Patel, Vishal M},
  journal={MICCAI},
  pages={36--46},
  year={2021}
}

@inproceedings{sandler2018mobilenetv2,
  title={MobileNetV2: Inverted residuals and linear bottlenecks},
  author={Sandler, Mark and Howard, Andrew and Zhu, Menglong and Zhmoginov, Andrey and Chen, Liang-Chieh},
  booktitle={CVPR},
  pages={4510--4520},
  year={2018}
}

@article{howard2017mobilenets,
  title={MobileNets: Efficient convolutional neural networks for mobile vision applications},
  author={Howard, Andrew G and Zhu, Menglong and Chen, Bo and Kalenichenko, Dmitry and Wang, Weijun and Weyand, Tobias and Andreetto, Marco and Adam, Hartmut},
  journal={arXiv preprint arXiv:1704.04861},
  year={2017}
}

@inproceedings{ioffe2015batch,
  title={Batch normalization: Accelerating deep network training by reducing internal covariate shift},
  author={Ioffe, Sergey and Szegedy, Christian},
  booktitle={ICML},
  pages={448--456},
  year={2015}
}

@inproceedings{zhang2018shufflenet,
  title={ShuffleNet: An extremely efficient convolutional neural network for mobile devices},
  author={Zhang, Xiangyu and Zhou, Xinyu and Lin, Mengxiao and Sun, Jian},
  booktitle={CVPR},
  pages={6848--6856},
  year={2018}
}

@inproceedings{rahman2025mkunet,
  title={Multi-scale and multi-kernel {U-Net} for medical image segmentation},
  author={Rahman, Md Mostafijur and Marculescu, Radu},
  booktitle={ICCV},
  year={2025}
}

@article{isensee2021nnunet,
  title={{nnU-Net}: A self-configuring method for deep learning-based biomedical image segmentation},
  author={Isensee, Fabian and Jaeger, Paul F and Kohl, Simon A A and Petersen, Jens and Maier-Hein, Klaus H},
  journal={Nature Methods},
  volume={18},
  number={2},
  pages={203--211},
  year={2021},
  doi={10.1038/s41592-020-01008-z}
}

@inproceedings{rahman2024emcad,
  title={{EMCAD}: Efficient multi-scale convolutional attention decoding for medical image segmentation},
  author={Rahman, Md Mostafijur and Munir, Mustafa and Marculescu, Radu},
  booktitle={Proceedings of the IEEE/CVF Conference on Computer Vision and Pattern Recognition},
  pages={11769--11779},
  year={2024}
}

@inproceedings{zhou2025nnwnet,
  title={{nnWNet}: Rethinking the use of Transformers in biomedical image segmentation and calling for a unified evaluation benchmark},
  author={Zhou, Yanfeng and Li, Lingrui and Lu, Le and Xu, Minfeng},
  booktitle={Proceedings of the IEEE/CVF Conference on Computer Vision and Pattern Recognition},
  pages={20852--20862},
  year={2025}
}

@inproceedings{li2019selective,
  title={Selective kernel networks},
  author={Li, Xiang and Wang, Wenhai and Hu, Xiaolin and Yang, Jian},
  booktitle={CVPR},
  pages={510--519},
  year={2019}
}

@article{wang2021sk,
  title={{SK-UNet}: An improved {U-Net} model with selective kernel for the segmentation of multi-scale brain tumors},
  author={Wang, Xin and Jiang, Xinrui and Ding, Hui and Liu, Jie},
  journal={IEEE Sensors Journal},
  volume={21},
  number={12},
  pages={13777--13789},
  year={2021}
}

@inproceedings{chen2020dynamic,
  title={Dynamic convolution: Attention over convolution kernels},
  author={Chen, Yinpeng and Dai, Xiyang and Liu, Mengchen and Chen, Dongdong and Yuan, Lu and Liu, Zicheng},
  booktitle={CVPR},
  pages={11030--11039},
  year={2020}
}

@inproceedings{woo2018cbam,
  title={{CBAM}: Convolutional block attention module},
  author={Woo, Sanghyun and Park, Jongchan and Lee, Joon-Young and Kweon, In So},
  booktitle={ECCV},
  pages={3--19},
  year={2018}
}

@article{cheng2022resgaNet,
  title={{ResGANet}: Residual group attention network for medical image classification and segmentation},
  author={Cheng, Junlong and Tian, Shengwei and Yu, Long and Gao, Chengrui and Kang, Xin and Ma, Xiang and Wu, Weidong and Liu, Shuangming and Lu, Hongchun},
  journal={Medical Image Analysis},
  volume={76},
  pages={102313},
  year={2022}
}

@inproceedings{katharopoulos2020lin,
  title={Transformers are {RNNs}: Fast autoregressive transformers with linear attention},
  author={Katharopoulos, Angelos and Vyas, Apoorv and Pappas, Nikolaos and Fleuret, Fran{\c{c}}ois},
  booktitle={ICML},
  pages={5156--5165},
  year={2020}
}

@inproceedings{shi2016real,
  title={Real-time single image and video super-resolution using an efficient sub-pixel convolutional neural network},
  author={Shi, Wenzhe and Caballero, Jose and Husz{\'a}r, Ferenc and Totz, Johannes and Aitken, Andrew P and Bishop, Rob and Rueckert, Daniel and Wang, Zehan},
  booktitle={CVPR},
  pages={1874--1883},
  year={2016}
}

@inproceedings{dosovitskiy2020image,
  title={An image is worth 16x16 words: Transformers for image recognition at scale},
  author={Dosovitskiy, Alexey and Beyer, Lucas and Kolesnikov, Alexander and Weissenmeyer, Dirk and Zhai, Xiaohua and Unterthiner, Thomas and Dehghani, Mostafa and Minderer, Matthias and Heigold, Georg and Gelly, Sylvain and Uszkoreit, Jakob and Houlsby, Neil},
  booktitle={ICLR},
  year={2021}
}

@inproceedings{liu2021swin,
  title={Swin Transformer: Hierarchical vision transformer using shifted windows},
  author={Liu, Ze and Lin, Yutong and Cao, Yue and Hu, Han and Wei, Yixuan and Zhang, Zheng and Lin, Stephen and Guo, Baining},
  booktitle={ICCV},
  pages={10012--10022},
  year={2021}
}

@inproceedings{wu2018group,
  title={Group normalization},
  author={Wu, Yuxin and He, Kaiming},
  booktitle={ECCV},
  pages={3--19},
  year={2018}
}

@inproceedings{ni2019raunet,
  title={Raunet: Residual attention u-net for semantic segmentation of cataract surgical instruments},
  author={Ni, Zhen-Liang and Bian, Gui-Bin and Zhou, Xiao-Hu and Hou, Zeng-Guang and Xie, Xiao-Liang and Wang, Chen and Zhou, Yan-Jie and Li, Rui-Qi and Li, Zhen},
  booktitle={International Conference on Neural Information Processing},
  pages={139--149},
  year={2019},
  organization={Springer}
}

@article{zhou2019unet++,
  title={Unet++: Redesigning skip connections to exploit multiscale features in image segmentation},
  author={Zhou, Zongwei and Siddiquee, Md Mahfuzur Rahman and Tajbakhsh, Nima and Liang, Jianming},
  journal={IEEE transactions on medical imaging},
  volume={39},
  number={6},
  pages={1856--1867},
  year={2019},
  publisher={ieee}
}

@inproceedings{wang2018non,
  title={Non-local neural networks},
  author={Wang, Xiaolong and Girshick, Ross and Gupta, Abhinav and He, Kaiming},
  booktitle={Proceedings of the IEEE conference on computer vision and pattern recognition},
  pages={7794--7803},
  year={2018}
}

@article{chen2024transunet,
  title={TransUNet: Rethinking the U-Net architecture design for medical image segmentation through the lens of transformers},
  author={Chen, Jieneng and Mei, Jieru and Li, Xianhang and Lu, Yongyi and Yu, Qihang and Wei, Qingyue and Luo, Xiangde and Xie, Yutong and Adeli, Ehsan and Wang, Yan and others},
  journal={Medical Image Analysis},
  volume={97},
  pages={103280},
  year={2024},
  publisher={Elsevier}
}

@inproceedings{wazir2025rethinking,
  title={Rethinking decoder design: Improving biomarker segmentation using depth-to-space restoration and residual linear attention},
  author={Wazir, Saad and Kim, Daeyoung},
  booktitle={Proceedings of the IEEE/CVF Conference on Computer Vision and Pattern Recognition},
  pages={30861--30871},
  year={2025}
}

@inproceedings{valanarasu2022unext,
  title={{UNeXt}: {MLP}-based rapid medical image segmentation network},
  author={Valanarasu, Jeya Maria Jose and Patel, Vishal M},
  booktitle={MICCAI},
  pages={23--33},
  year={2022}
}

@article{al2020dataset,
  title={Dataset of breast ultrasound images},
  author={Al-Dhabyani, Walid and Gomaa, Mohammed and Khaled, Hussien and Fahmy, Aly},
  journal={Data in brief},
  volume={28},
  pages={104863},
  year={2020},
  publisher={Elsevier}
}

@article{bernal2015wm,
  title={WM-DOVA maps for accurate polyp highlighting in colonoscopy: Validation vs. saliency maps from physicians},
  author={Bernal, Jorge and S{\'a}nchez, F Javier and Fern{\'a}ndez-Esparrach, Gloria and Gil, Debora and Rodr{\'\i}guez, Cristina and Vilari{\~n}o, Fernando},
  journal={Computerized medical imaging and graphics},
  volume={43},
  pages={99--111},
  year={2015},
  publisher={Elsevier}
}

@article{vazquez2017benchmark,
  title={A benchmark for endoluminal scene segmentation of colonoscopy images},
  author={V{\'a}zquez, David and Bernal, Jorge and S{\'a}nchez, F Javier and Fern{\'a}ndez-Esparrach, Gloria and L{\'o}pez, Antonio M and Romero, Adriana and Drozdzal, Michal and Courville, Aaron},
  journal={Journal of healthcare engineering},
  volume={2017},
  number={1},
  pages={4037190},
  year={2017},
  publisher={Wiley Online Library}
}

@article{caicedo2019nucleus,
  title={Nucleus segmentation across imaging experiments: the 2018 Data Science Bowl},
  author={Caicedo, Juan C and Goodman, Allen and Karhohs, Kyle W and Cimini, Beth A and Ackerman, Jeanelle and Haghighi, Marzieh and Heng, CherKeng and Becker, Tim and Doan, Minh and McQuin, Claire and others},
  journal={Nature methods},
  volume={16},
  number={12},
  pages={1247--1253},
  year={2019},
  publisher={Nature Publishing Group US New York}
}

@article{naylor2018segmentation,
  title={Segmentation of nuclei in histopathology images by deep regression of the distance map},
  author={Naylor, Peter and La{\'e}, Marick and Reyal, Fabien and Walter, Thomas},
  journal={IEEE transactions on medical imaging},
  volume={38},
  number={2},
  pages={448--459},
  year={2018},
  publisher={IEEE}
}

@inproceedings{pedraza2015open,
  title={An open access thyroid ultrasound image database},
  author={Pedraza, Lina and Vargas, Carlos and Narv{\'a}ez, Fabi{\'a}n and Dur{\'a}n, Oscar and Mu{\~n}oz, Emma and Romero, Eduardo},
  booktitle={10th International symposium on medical information processing and analysis},
  volume={9287},
  pages={188--193},
  year={2015},
  organization={SPIE}
}

@article{Qin_2020_PR,
title = {U2-Net: Going Deeper with Nested U-Structure for Salient Object Detection},
author = {Qin, Xuebin and Zhang, Zichen and Huang, Chenyang and Dehghan, Masood and Zaiane, Osmar and Jagersand, Martin},
journal = {Pattern Recognition},
volume = {106},
pages = {107404},
year = {2020}
}
}

\end{document}